\documentclass[final,5p,times]{elsarticle}

\usepackage{amsmath}
\usepackage{amssymb}
\usepackage{mathtools}
\usepackage{graphicx}
\usepackage{booktabs}
\usepackage{array}
\usepackage{dcolumn}
\usepackage{xcolor}
\usepackage{xurl}
\usepackage{hyperref}
\usepackage{tikz}
\usepackage{chngcntr}
\usetikzlibrary{calc}

\biboptions{numbers,sort&compress}

\newcolumntype{d}[1]{D{.}{.}{#1}}

\hypersetup{hidelinks}

\begin{document}

\begin{frontmatter}

\title{Emergence and Amplification of Motivic Recurrence in Self-Supervised Full-Length Music Generation}

\author[inst1]{Yungang Yi\corref{cor1}}
\ead{yungang.yi@autuni.ac.nz}
\cortext[cor1]{Corresponding author.}

\address[inst1]{Auckland University of Technology, Auckland, New Zealand}

\begin{abstract}

A central question in artificial intelligence is whether higher-level capabilities can emerge from predictive learning of observable data without supervision specifying the underlying concepts or desirable outcomes. Music provides a distinctive domain for investigating this question: existing works embody the outcomes of human creativity, but their underlying compositional processes are not explicitly revealed, and musical creation admits numerous valid possibilities. Although self-supervised next-token prediction (NTP) captures local relationships between musical events, higher-level musical organization has often been modeled using explicit structural representations or additional supervision. We investigate the emergence and amplification of motivic recurrence through end-to-end NTP on full-length expressive musical performances. Counterintuitively, combining predominantly recurrent memory with a limited number of global attention layers facilitates long-range recurrence more effectively than either memory mechanism alone among the architectures evaluated. Memory interventions suggest complementary roles in retrieving and continuing musical material. We further amplify recurrence by temporally aggregating and redistributing learning signals derived from differences in the model's predictions under restricted and unrestricted attentive memory, without introducing additional musical targets or inference-time mechanisms. The proposed approach approximately doubles long-range recurrence and increases motivic return by a factor of 2.4 relative to conventional NTP training. Shuffled weights remove these improvements despite nearly identical validation prediction losses. Our findings provide evidence that higher-level musical capabilities can emerge from low-level predictive learning and be amplified through learning signals generated by the model itself.

\end{abstract}


\end{frontmatter}

\section{Introduction}
\label{sec:introduction}

A central question in artificial intelligence is whether higher-level capabilities can emerge from predictive learning of observable data without explicit supervision specifying underlying concepts, reasoning processes, or desirable outcomes. Although large-scale autoregressive models demonstrate capabilities beyond next-token prediction (NTP) \citep{brown2020language}, their refinement frequently relies on additional demonstrations, preferences, or evaluations \citep{ouyang2022training}. Music provides a distinctive setting for investigating predictive learning alone: existing works embody human creativity without explicitly revealing the compositional processes that produced them. Moreover, musical creation admits many valid possibilities: a continuation is not necessarily incorrect because it differs from the original composition, and its value cannot be reliably determined by adherence to a single predefined solution. Consequently, constructing supervisory signals that capture desirable higher-level creative capabilities is particularly challenging.

We investigate self-supervised learning without human-provided musical annotations, predefined structural targets, or external evaluative signals for individual training events. We use emergence to describe the acquisition of capabilities not explicitly specified as training targets, rather than an abrupt transition with model scale or training duration. Such a learning paradigm also offers practical scope for scaling beyond existing datasets such as Aria-MIDI \citep{bradshaw2025aria} to vast collections of historical recordings via automatic music transcription.

Despite advances in long-context music generation \citep{huang2019music,yi2025perceivers}, maintaining stylistic, tonal, or rhythmic consistency is not equivalent to developing musical ideas. Higher-level capabilities such as motivic recurrence and thematic transformation involve relationships between temporally distant musical materials, central to human composition \citep{dai2022missing}. Existing approaches often incorporate thematic conditions, structure-aware attention, or hierarchical representations \citep{shih2023theme,yu2022museformer,wang2024wholesong}. Such approaches demonstrate the value of incorporating musical structural knowledge, but systematic evidence that the ability to relate distant musical ideas can emerge from predicting elementary events alone remains limited, particularly for full-length expressive performances. The question is therefore not merely whether models can generate increasingly long coherent sequences, but whether they can acquire the organizational capabilities underlying those sequences.

An important challenge is that the strong local statistical dependencies between musical events permit relatively accurate predictions from short contexts. Under uniform cross-entropy (CE), learning signals associated with distant information may be diluted by locally predictable events; increasing the available context alone may therefore be insufficient. We focus on motivic recurrence as a measurable instance of higher-level musical organization and investigate three questions: (RQ1) which memory architectures facilitate its emergence under conventional NTP; (RQ2) how recurrent and attentive memory contribute to this behavior; and (RQ3) whether the emergent capability can be amplified using the model's own predictive signals.

Among comparable-sized architectures, hybrids combining recurrent memory with a limited number of global attention blocks exhibit stronger recurrence than purely recurrent or attentive models. Motivated by this finding and context-sensitive token weighting \citep{fang2025perplexity,helm2025token}, we compare predictions under different attention memory horizons while preserving recurrent memory. We temporally aggregate the resulting differences and redistribute the learning signals within the original prediction task, rather than explicitly rewarding recurrence.

Experiments show that the proposed weighting approximately doubles extended recurrence and increases motivic return by a factor of 2.4 without additional musical targets, parameters, or inference computation. The results suggest that the acquisition of higher-level capabilities depends not only on the prediction targets but also on the organization of memory and learning signals. Audio examples of generated musical performances are available at \url{https://musicreturn.github.io}.

\begin{figure*}[t]
    \centering
    \includegraphics[width=\textwidth]{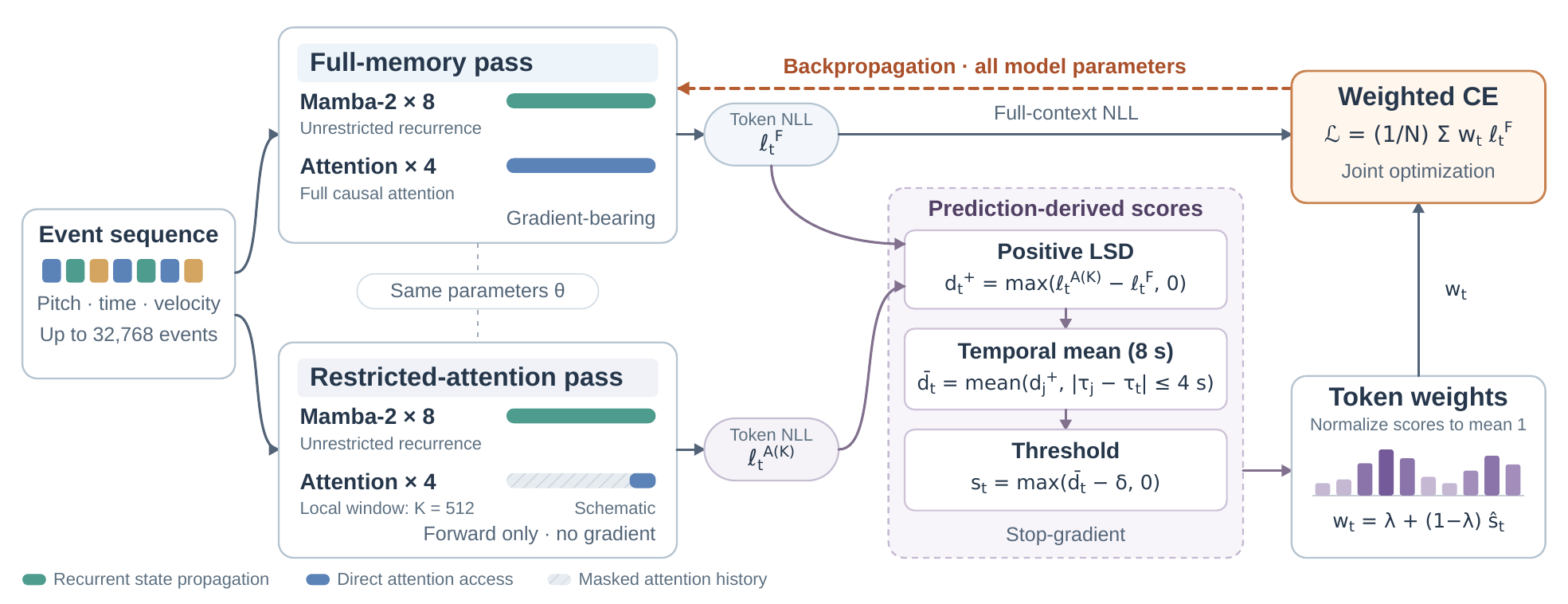}
    \caption{Memory-aware token weighting. Two passes share parameters and unrestricted recurrent memory but differ in attention history. Positive prediction differences are temporally smoothed, thresholded, and normalized to weight the full-memory prediction loss; only this loss carries gradients to all trainable parameters.}
    \label{fig:memory_aware_weighting}
\end{figure*}

\section{Related Work}
\label{sec:related_work}

\subsection{Self-Supervised Learning of Musical Structure}

Autoregressive language models exhibit capabilities such as few-shot learning from NTP \citep{brown2020language}, whereas instruction following and preference alignment commonly use additional supervision \citep{ouyang2022training}. In music, multiple valid creative outcomes complicate the construction of analogous supervisory signals.

Event-based representations model expressive performances directly through pitch, timing, and velocity events \citep{oore2020feeling}, preserving the temporal flexibility and dynamics that would otherwise require explicit alignment to a score. Music Transformer and subsequent long-context models have demonstrated improved musical coherence over extended sequences \citep{huang2019music,yi2025perceivers}. However, the ability to maintain coherence does not necessarily establish relationships between distant musical ideas, and evidence for motivic recurrence emerging through end-to-end NTP of full-length performances remains limited.

Several approaches incorporate structure more directly. Museformer uses structurally informed fine- and coarse-grained attention over bars \citep{yu2022museformer}; Theme Transformer conditions generation on automatically identified themes \citep{shih2023theme}; Compose \& Embellish separates structural generation and expressive realization \citep{wu2023compose}; and hierarchical diffusion and PerceiverS model musical dependencies at multiple levels of abstraction \citep{wang2024wholesong,yi2025perceivers}. These approaches are complementary to our investigation of whether recurrence can emerge and be amplified without explicitly specifying the desired musical structures or employing external per-token evaluative signals.

\subsection{Memory Mechanisms}

Self-attention provides content-dependent access to earlier token representations \citep{vaswani2017attention}, while selective state space models propagate compressed recurrent states \citep{gu2024mamba,dao2024transformers}. Their differing inductive biases affect associative recall \citep{arora2024zoology} and motivate hybrid architectures combining recurrence and attention, such as Samba \citep{ren2025samba}. Similar combinations have been investigated for symbolic music generation with diffusion models \citep{xu2026efficient}. Learned hierarchical alternatives include the Byte Latent Transformer (BLT) and H-Net, which form dynamic patches or chunks without explicit semantic annotation \citep{pagnoni2025byte,hwang2026dynamic}. While these methods primarily investigate efficient sequence modeling, they also motivate a question about the relationship between representational compression and the emergence of higher-level musical structure. Our study examines the consequences of these memory and compression mechanisms for emergent musical recurrence, rather than assuming greater attention capacity necessarily improves it.

\subsection{Context-Sensitive Learning Signals}

The benefits of distant context in language modeling can be concentrated among relatively few prediction positions \citep{sun2021long}. LongPPL and LongCE identify context-sensitive tokens by contrasting predictions at different context lengths \citep{fang2025perplexity}, and related token-weighting methods emphasize positions that benefit from extended context \citep{helm2025token}. Auxiliary prediction objectives have also been proposed to encourage the utilization of recurrent memory in hybrid architectures \citep{lee2026balancing}. Our approach instead isolates the contribution of directly accessible attentive history while preserving recurrence, aggregates prediction differences in performance time, and uses them only to weight full-context NTP. Motivic recurrence is evaluated after training, not used as a token-level training target.

\section{Model and Training Framework}
\label{sec:model}

\subsection{Memory Architectures}
\label{sec:architectures}

We compare seven configurations across five architectural families (Table~\ref{tab:model_configurations}). The non-hierarchical models use a hidden dimension of 512 and operate directly on musical events. Attention blocks employ eight heads, rotary positional embeddings, and SwiGLU feed-forward networks with intermediate dimension 1,536; recurrent layers use Mamba-2. Since an attention block has approximately twice as many parameters as a recurrent layer, the number of layers is adjusted to maintain comparable trainable parameter budgets. In hybrids, global causal attention blocks are distributed approximately evenly among recurrent layers, without predefined musical functions. All non-hierarchical attention is unrestricted during conventional training and inference. The attention-only and recurrent-only configurations isolate the availability of these two memory mechanisms at the architectural level. Hybrids retain the same event-level representation throughout and combine sequential state propagation with direct content-dependent retrieval. This permits an empirical comparison of memory allocation without manually assigning local or global musical functions to layers.

\begin{table}[t]
    \centering
    \caption{Architectural configurations and trainable parameter counts. T and m denote attention blocks and Mamba-2 layers.}
    \label{tab:model_configurations}
    \begin{tabular}{lccc}
        \toprule
        Model & Mamba-2 & Attention & Params (M) \\
        \midrule
        m16    & 16 & 0 & 27.9 \\
        T2m12  & 12 & 2 & 27.9 \\
        T4m8   & 8  & 4 & 27.8 \\
        T6m4   & 4  & 6 & 27.7 \\
        T8     & 0  & 8 & 27.7 \\
        \midrule
        H84c4  & 8  & 4 & 28.6 \\
        BLTe4  & -- & -- & 28.7 \\
        \bottomrule
    \end{tabular}
\end{table}

We also evaluate two learned hierarchical adaptations. H84c4 (H-Net) retains the layer counts of T4m8, with two event-resolution recurrent layers on each side of a central chunk-level network; each chunk is represented by its first hidden state. Its target compression ratio is four, and its architectural load-balancing loss has coefficient 0.03. BLTe4 (BLT) uses two local encoder, four global Transformer, two local decoder, and two cross-attention layers. A frozen entropy model trained separately on Aria-MIDI for 24,000 steps defines patches of target size four (maximum eight), represented by their mean hidden state. Local self-attention uses a 512-event window. The reported generative parameter count excludes this frozen entropy model. Neither hierarchy uses beat, bar, or thematic labels in its segmentation.

\subsection{Memory-Specific Probing}
\label{sec:memory_probing}

For a sequence $\mathbf{x}=(x_1,\ldots,x_T)$, let $\ell_t^F=-\log p_\theta^F(x_t\mid\mathbf{x}_{<t})$ denote the token NLL under unrestricted attentive and recurrent memory. To examine the utilization of historical information in a trained model, we intervene on individual memory pathways with parameters fixed. The attention intervention masks designated historical key--value positions while preserving recurrent propagation; the recurrent intervention resets states at designated positions while maintaining causal attention. Let $\ell_t^A$ and $\ell_t^M$ denote the respective losses. Their predictive effects over target positions $\mathcal{J}$ are summarized by
\begin{equation}
    D^m(\mathcal{J})=\frac{1}{|\mathcal{J}|}\sum_{t\in\mathcal{J}}(\ell_t^m-\ell_t^F),\quad m\in\{A,M\}.
    \label{eq:memory_effect}
\end{equation}

A positive value indicates increased prediction loss. We evaluate both teacher-forced prediction and sampled recurrence under these interventions (Section~\ref{sec:experimental_setup}). The interventions measure sensitivity to each pathway, not an independent decomposition of memory: recurrent states can contain information previously retrieved through attention, and attentive representations can contain information accumulated by recurrence. Targeted masking of previously presented material and matched masks of unrelated history help distinguish material-specific retrieval from general disruption of memory access. Recurring passages are identified only for this post-training analysis.

\begin{figure*}[t]
    \centering
    \includegraphics[width=\textwidth]{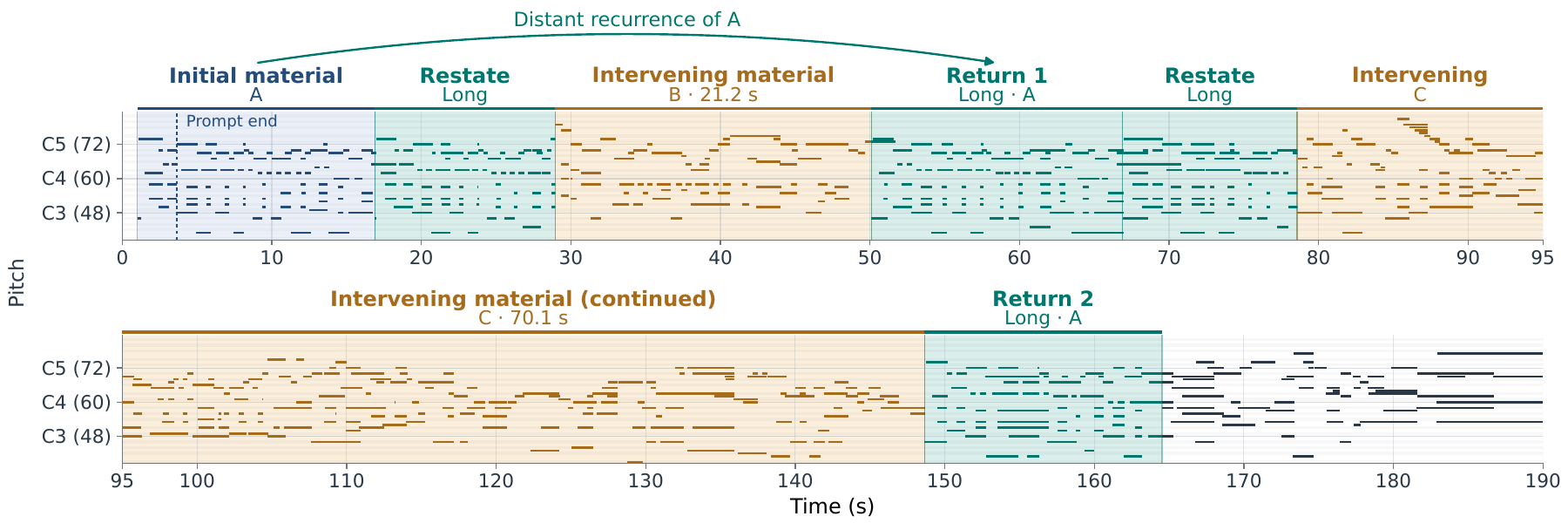}
    \caption{Illustrative example of motivic recurrence in a generated piano performance. Restate and Return are distinguished by the presence of an extended intervening passage. Both contribute to Long. Highlighted regions indicate approximate musical passage boundaries.}
    \label{fig:recurrence_example}
\end{figure*}

\subsection{Memory-Aware Token Weighting}
\label{sec:memory_aware_weighting}

Uniform CE assigns equal weight to all valid prediction positions $\mathcal{I}$, potentially diluting learning signals associated with distant information. To estimate which events benefit from remote attentive information, we perform two forward passes with the same current model parameters (Figure~\ref{fig:memory_aware_weighting}). The full-memory pass provides both the reference losses and the gradient-bearing predictions. The restricted pass masks every attention layer so that position $i$ directly attends only to positions $j$ satisfying $0\leq i-j\leq K$, where $K$ is the number of accessible preceding events. Recurrent state propagation remains unrestricted in both passes, so any difference reflects the benefit of extending direct attentive retrieval in the presence of recurrent history, rather than truncating all historical information. Let $\ell_t^{A(K)}$ denote the restricted loss. We retain the positive long-short difference (LSD):
\begin{equation}
    d_t=\ell_t^{A(K)}-\ell_t^F,
    \qquad d_t^+=\max(d_t,0).
    \label{eq:memory_lsd}
\end{equation}

Musical ideas unfold across temporally related events rather than isolated tokens, and the representation of a single musical passage may require pitch, time-shift, and velocity events. We aggregate these differences over neighborhoods defined in physical performance time, accommodating expressive timing and variable event density without structural annotations. For event timestamp $\tau_t$ (from cumulative time-shift events) and interval $S$, define
\begin{align}
    \mathcal{N}_t(S)&=\{j\in\mathcal{I}:|\tau_j-\tau_t|\leq S/2\},\label{eq:temporal_neighborhood}\\
    \bar{d}_t&=\frac{1}{|\mathcal{N}_t(S)|}\sum_{j\in\mathcal{N}_t(S)}d_j^+,\label{eq:smoothed_lsd}\\
    s_t&=\operatorname{sg}[\max(\bar{d}_t-\delta,0)],\label{eq:memory_score}
\end{align}
where $\delta$ is a fixed threshold suppressing weak signals and $\operatorname{sg}$ is the stop-gradient operation. The temporal neighborhood may include future target events because it determines training weights only; all gradient-bearing predictions remain causal.

Following \citet{helm2025token}, we normalize scores within each sequence and interpolate with uniform weights:
\begin{equation}
    \hat{s}_t=\frac{Ns_t}{\sum_{j\in\mathcal{I}}s_j},
    \qquad w_t=\lambda+(1-\lambda)\hat{s}_t,
    \label{eq:memory_weight}
\end{equation}
where $N=|\mathcal{I}|$, $0<\lambda\leq1$, and uniform weights are used when all scores are zero. The mean weight is one; events with zero score retain weight $\lambda$.

The full-context weighted CE (WCE) objective is
\begin{equation}
    \mathcal{L}_{\mathrm{WCE}}=\frac{1}{N}\sum_{t\in\mathcal{I}}w_t\ell_t^F,
    \label{eq:memory_wce}
\end{equation}
which reduces to conventional CE for $w_t=1$. Gradients pass only through the full-memory prediction losses; the restricted pass and token weights are detached. All trainable recurrent and attentive parameters are jointly optimized. The method adds a restricted forward pass during weighted training but leaves the architecture and inference procedure unchanged. Neither motive identities nor recurrence scores are used to determine individual training weights.

\section{Experimental Setup}
\label{sec:experimental_setup}

\subsection{Dataset and Representation}
\label{sec:dataset}

We use Aria-MIDI \citep{bradshaw2025aria}, expressive piano performances transcribed from audio recordings without explicit beat, bar, phrase, or thematic annotations. To reduce leakage, performances of the same composition are grouped using metadata and pitch-sequence fingerprints before partitioning into 32,342 training, 90 validation, and 90 test performances (approximately 2,334 training hours before length filtering). An event-based representation \citep{oore2020feeling} encodes note-on, note-off, time-shift, and velocity events using 393 tokens, 10-ms time resolution, and 32 velocity levels. Complete performances within 32,768 events are retained; longer performances are excluded rather than segmented. Training uses pitch transposition and temporal stretching; evaluation is unaugmented.

\begin{table*}[t]
\centering
\caption{Architecture comparison after 10,000 steps. Val. NLL (nats/event) is mean $\pm$ SD across three training seeds; SSRR and Any Long (\%) are mean $\pm$ SD across nine training--sampling seed combinations. Real Long is the duration-matched real-continuation reference.}
\label{tab:architecture_recurrence}
\small
\setlength{\tabcolsep}{4pt}
\begin{tabular}{lccccccc}
\toprule
Architecture & Val. NLL & Long & Return & Restate & Static & Any Long & Real Long \\
\midrule
m16 & $1.5451\pm0.0039$ & $0.03\pm0.05$ & $0.01\pm0.02$ & $0.02\pm0.05$ & $8.5\pm2.1$ & $0.7\pm1.2$ & 15.9 \\
T2m12 & $1.4779\pm0.0008$ & $1.23\pm0.36$ & $0.88\pm0.17$ & $0.36\pm0.34$ & $10.9\pm2.6$ & $\mathbf{21.7}\pm3.7$ & 16.1 \\
T4m8 & $\mathbf{1.4758}\pm0.0011$ & $\mathbf{1.28}\pm0.59$ & $\mathbf{0.89}\pm0.49$ & $0.38\pm0.16$ & $11.0\pm3.3$ & $21.1\pm4.2$ & 15.7 \\
T6m4 & $1.4826\pm0.0017$ & $1.06\pm0.37$ & $0.67\pm0.23$ & $0.39\pm0.23$ & $9.9\pm3.2$ & $18.9\pm3.2$ & 15.9 \\
T8 & $1.5349\pm0.0111$ & $0.62\pm0.22$ & $0.32\pm0.16$ & $0.29\pm0.12$ & $11.2\pm2.3$ & $12.2\pm4.4$ & 15.8 \\
H-Net & $1.5230\pm0.0029$ & $0.55\pm0.51$ & $0.28\pm0.24$ & $0.27\pm0.28$ & $11.7\pm2.1$ & $9.1\pm3.3$ & 15.9 \\
BLT & $1.5778\pm0.0048$ & $0.11\pm0.10$ & $0.07\pm0.06$ & $0.05\pm0.05$ & $6.6\pm1.4$ & $3.3\pm2.0$ & 16.1 \\
\bottomrule
\end{tabular}
\end{table*}

\begin{figure}[t]
    \centering
    \includegraphics[width=\columnwidth]{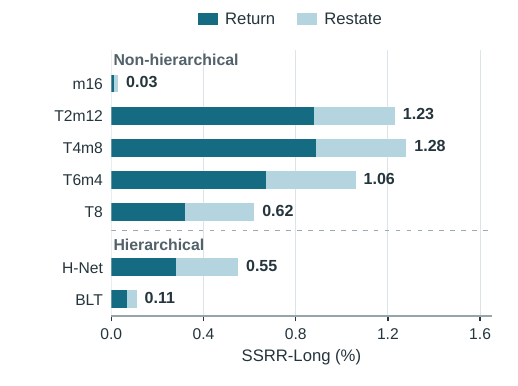}
    \caption{Motivic recurrence across memory architectures trained with conventional NTP. Stacked bars decompose mean Long into Return and Restate.}
    \label{fig:architecture_recurrence}
\end{figure}

\subsection{Training and Weighting Comparisons}
\label{sec:training_protocol}

Generative models are trained from scratch for 10,000 AdamW optimization steps with a 300-step warmup, stable learning rate through step 8,000, and decay over the last 2,000 steps. The peak learning rate is $3\times10^{-3}$ for non-hierarchical models and $10^{-3}$ for H84c4 and BLTe4 (selected by validation sweeps); the non-hierarchical final rate is $10^{-4}$. We accumulate gradients over 16 one-sequence micro-batches per step and exclude padding from losses and metrics.

For RQ3, all weighted T4m8 models and CE controls continue from the corresponding step-8,000 CE checkpoint to step 10,000 with matched optimizer states, schedules, data streams, and augmentation. Comparisons are matched by optimization steps, not total compute. Context-WCE ($\lambda=0.75$) restricts the whole model using overlapping input windows with 1,024 preceding events and stride 512. Dense LSD uses the absolute prediction difference with restricted attention only; its window is 1,024 events and $\lambda\in\{0.75,0.5\}$. Smoothed LSD uses positive differences, $S=8$ s, $\lambda=0.75$, and $K\in\{1024,512\}$ with thresholds $\delta=0.107$ and $0.176$, respectively.

The thresholds are calibrated from validation prediction differences at the step-8,000 reference checkpoint to yield approximately 30.8\% nonzero scores. The target sparsity was informed by preliminary comparisons with an automatically computed musical similarity signal, but no similarity scores determine individual training weights. Shuffled controls randomly reassign weights within predefined position ranges of each sequence, preserving weight distributions and approximate location while disrupting event-specific assignment.

\subsection{Generation and Probing Protocols}
\label{sec:generation_protocol}

For RQ1 and RQ3, the 60 test performances containing at least 4,096 events provide prompts of their first 64 events. Models generate 8,196 subsequent events with EOS disabled. Hierarchical sampling first samples the event type (temperature 0.85, top-$p$ 0.92) and then the event from its unchanged conditional distribution; no repetition penalties are used. Three training seeds and three sampling seeds (42, 43, 44), shared across models, give 540 continuations per configuration.

For RQ2, self-similarity and note-level alignment identify 76 eligible recurrence positions in held-out validation and test performances, with at least eight seconds of intervening material. The initiation prompt ends immediately before the return, while the continuation prompt includes its first two seconds. For each position and condition, we sample 16 continuations of 1,024 events using a fixed trained T4m8 checkpoint. Recurrent resets retain 32, 256, or 1,024 recent events (or occur at return onset during continuation). Target attention masks remove access to earlier occurrences of the returning material; matched control masks remove an equivalent number of unrelated historical positions. Controls are available for 63 of the identified positions. Teacher-forced NLL changes before and during the recurring passages complement the sampled continuations, separating predictive dependence on earlier material from successful return generation.

\subsection{Evaluation Metrics and Statistics}
\label{sec:evaluation_metrics}

Predictive performance is measured by unweighted validation NLL under unrestricted causal memory (perplexity is its exponential). Musical recurrence is evaluated using the Self-Similarity Repetition Ratio (SSRR) v0.3.0\footnote{\url{https://github.com/emianity/SSRR}} on performance-level musical information at 0.25-s resolution and an eight-second matching interval. For scored frames $\mathcal{F}$, we define
\begin{equation}
    \mathrm{SSRR}_c=\frac{1}{|\mathcal{F}|}\sum_{i\in\mathcal{F}}\mathbb{1}_c(i),
    \label{eq:ssrr}
\end{equation}
where $c$ denotes Long (extended non-static recurrence), Return (recurrence following at least eight seconds of intervening material), Restate (extended recurrence with a shorter interval), or Static (repetitive textures). By construction, Long equals Return plus Restate. Any Long denotes the proportion of samples with nonzero Long. Static distinguishes recurrence from repetitive textures. Our focus is recurrence, not overall musical quality. Figure~\ref{fig:recurrence_example} illustrates the distinction between Restate and Return in a generated performance, where musical material is first restated and subsequently revisited after an intervening passage of contrasting material.

We score each continuation over its own duration and repeat comparisons within each pool after truncation to matched duration or matched note count per prompt. Real continuations are scored over the available reference material, truncated to the generated duration whenever sufficient material is available. They provide a reference recurrence rate rather than a prescribed target.

Validation NLL is reported across three training seeds; recurrence metrics are reported as mean $\pm$ sample SD across nine training--sampling seed combinations, each averaged over the same 60 prompts. The latter SD is descriptive, not the uncertainty of paired differences. For architecture and weighting comparisons, significance is evaluated after averaging seeds for each prompt, using two-sided paired sign-flip permutation tests (20,000 draws) and Holm correction within the corresponding comparison family. The prompt is the pairing unit, rather than treating 540 continuations as independent observations. Memory-probe controls are compared on corresponding eligible positions.

\begin{figure}[t]
    \centering
    \includegraphics[width=\columnwidth]{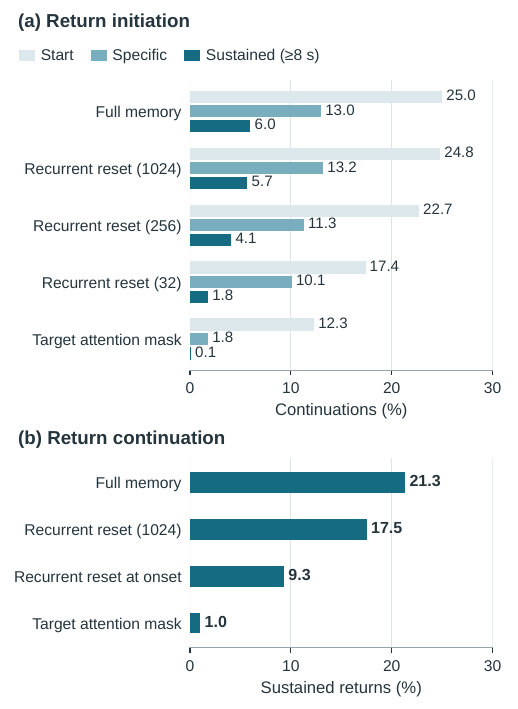}
    \caption{Memory interventions at recurrence (a) initiation and (b) continuation after the first two seconds are provided. Only conditions evaluated on the common set of recurrence positions are shown.}
    \label{fig:memory_probing_results}
\end{figure}

\begin{table}[t]
\centering
\caption{Return initiation. Start: a return to target material; Specific: target-specific returns; $\geq8$ s: sustained returns. All rates are percentages. Positions indicates the number of eligible prompts.}
\label{tab:return_initiation}
\small
\begin{tabular}{lrrrr}
\toprule
Condition & Positions & Start & Specific & $\geq 8$ s \\
\midrule
Full memory & 76 & 25.0 & 13.0 & 6.0 \\
Recurrent reset (1024) & 76 & 24.8 & 13.2 & 5.7 \\
Recurrent reset (256) & 76 & 22.7 & 11.3 & 4.1 \\
Recurrent reset (32) & 76 & 17.4 & 10.1 & 1.8 \\
Target attention mask & 76 & 12.3 & 1.8 & 0.1 \\
Control attention mask & 63 & 17.9 & 9.4 & 4.0 \\
\bottomrule
\end{tabular}
\end{table}

\begin{table}[t]
\centering
\caption{Return continuation after providing the first two seconds of the recurring passage.}
\label{tab:return_completion}
\small
\begin{tabular}{lrr}
\toprule
Condition & $\geq 8$ s (\%) & Matched duration (s) \\
\midrule
Full memory & 21.3 & 5.3 \\
Recurrent reset (1024) & 17.5 & 4.9 \\
Recurrent reset at onset & 9.3 & 3.8 \\
Target attention mask & 1.0 & 2.0 \\
Control attention mask & 17.8 & 4.8 \\
\bottomrule
\end{tabular}
\end{table}

\section{Results}
\label{sec:results}

\subsection{Emergence of Motivic Recurrence}
\label{sec:architecture_results}

Figure~\ref{fig:architecture_recurrence} and Table~\ref{tab:architecture_recurrence} show that m16 exhibits almost no extended recurrence (Long 0.03\%, Return 0.01\%; four of 540 samples with Long $>0$). Introducing just two global attention blocks raises Long to 1.23\%, and T4m8 reaches 1.28\%, with recurrence in more than 20\% of samples. Both improvements over m16 are significant ($p<0.001$, Holm-corrected).

Counterintuitively, increasing attention capacity further does not yield stronger recurrence: T8 achieves Long of 0.62\% and Return of 0.32\%. All three hybrids outperform T8 in Long ($p<0.05$ after correction), with the ordering evident under duration- and note-matched evaluation. Their mutual differences are not significant, so the experiment supports hybrid memory rather than an optimal layer ratio. We select T4m8 for subsequent experiments because it achieves the lowest validation NLL and strong recurrence.

H-Net achieves Long of 0.55\%, below T2m12, T4m8, and T6m4 (corrected $p=0.003$, $0.008$, and $0.032$), with no significant difference from T8. BLT reaches only 0.11\%, significantly below the other attention-containing architectures but above m16. Both hierarchical models have higher validation NLL than the hybrids, so their weaker recurrence cannot be attributed solely to compression.

\begin{table*}[t]
\centering
\caption{Loss-weighting comparison after 10,000 steps using the protocol in Table~\ref{tab:architecture_recurrence}. Shuffled controls preserve the corresponding weight distributions.}
\label{tab:wce_results}
\small
\setlength{\tabcolsep}{4pt}
\begin{tabular}{lccccccc}
\toprule
Training objective & Val. NLL & Long & Return & Restate & Static & Any Long & Real Long \\
\midrule
CE & $\mathbf{1.4758}\pm0.0011$ & $1.28\pm0.59$ & $0.89\pm0.49$ & $0.38\pm0.16$ & $11.0\pm3.3$ & $21.1\pm4.2$ & 15.7 \\
Context-WCE ($\lambda=0.75$) & $1.4874\pm0.0010$ & $1.34\pm0.47$ & $1.18\pm0.39$ & $0.16\pm0.15$ & $5.1\pm1.8$ & $25.2\pm6.5$ & 16.6 \\
Dense LSD ($\lambda=0.75$) & $1.4875\pm0.0011$ & $1.66\pm0.41$ & $1.48\pm0.40$ & $0.17\pm0.10$ & $5.5\pm1.5$ & $26.3\pm3.6$ & 16.7 \\
Dense LSD ($\lambda=0.5$) & $1.5066\pm0.0009$ & $1.45\pm0.34$ & $1.33\pm0.29$ & $0.12\pm0.13$ & $2.7\pm0.9$ & $28.0\pm5.2$ & 17.2 \\
Dense LSD (shuffled) & $1.4788\pm0.0012$ & $1.21\pm0.41$ & $0.89\pm0.30$ & $0.32\pm0.17$ & $12.9\pm1.3$ & $20.4\pm6.2$ & 15.8 \\
\midrule
Smoothed LSD (1024) & $1.4809\pm0.0012$ & $2.17\pm0.70$ & $1.62\pm0.59$ & $0.55\pm0.21$ & $10.5\pm2.0$ & $29.4\pm6.7$ & 16.1 \\
Smoothed LSD (1024, shuffled) & $1.4805\pm0.0012$ & $1.07\pm0.26$ & $0.76\pm0.29$ & $0.31\pm0.20$ & $12.0\pm2.2$ & $19.1\pm3.9$ & 15.6 \\
Smoothed LSD (512) & $1.4816\pm0.0011$ & $\mathbf{2.57}\pm1.05$ & $\mathbf{2.12}\pm0.79$ & $0.45\pm0.34$ & $11.8\pm2.6$ & $\mathbf{33.7}\pm7.3$ & 16.2 \\
Smoothed LSD (512, shuffled) & $1.4814\pm0.0011$ & $1.18\pm0.61$ & $0.79\pm0.46$ & $0.39\pm0.26$ & $11.5\pm1.8$ & $18.9\pm6.7$ & 15.7 \\
\bottomrule
\end{tabular}
\end{table*}

\subsection{Memory Mechanisms Underlying Motivic Recurrence}
\label{sec:memory_probing_results}

Figure~\ref{fig:memory_probing_results}(a) and Table~\ref{tab:return_initiation} show that restricting recurrent history to 1,024 events has little effect on initiation, whereas reducing it to 32 events reduces the start rate from 25.0\% to 17.4\% and sustained returns from 6.0\% to 1.8\%. Masking the earlier target material from attention has a much larger target-specific effect: specific initiation falls from 13.0\% to 1.8\%, and sustained returns to 0.1\%. Masking unrelated material causes no significant reduction in either specific initiation or sustained returns relative to the corresponding unmasked subset.

\begin{figure*}[t]
    \centering
    \includegraphics[width=\textwidth]{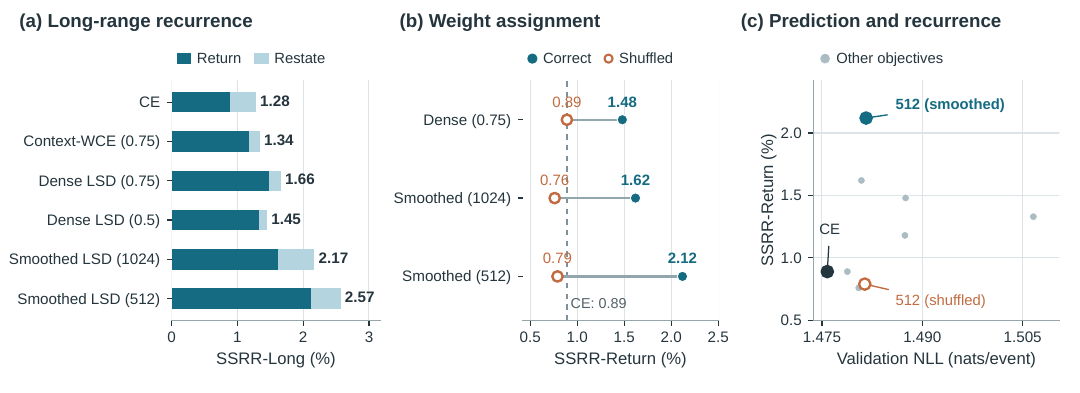}
    \caption{Amplification through memory-aware weighting. (a) Long-range recurrence by objective. (b) Return with correctly assigned and shuffled weights; dashed line: CE. (c) Validation NLL versus Return.}
    \label{fig:recurrence_amplification}
\end{figure*}

During return continuation (Figure~\ref{fig:memory_probing_results}(b), Table~\ref{tab:return_completion}), the 1,024-event recurrent restriction reduces sustained returns from 21.3\% to 17.5\% ($p=0.004$), and resetting at onset reduces them to 9.3\% ($p<0.001$). The target attention mask reduces sustained returns to 1.0\% ($p<0.001$); the control intervention is not significant ($p=0.31$).

Teacher-forced predictions corroborate the target-specific contribution of attention: masking earlier target material raises NLL by 0.33 versus 0.02 nats/event at matched return and non-return positions during the first two seconds, and by 0.67 versus 0.06 on note-on events. Together, the interventions suggest that attention provides direct access to earlier material while recurrence helps maintain the sequential context for its continuation. The concentration of the predictive effect at recurring passages motivates estimating memory-specific differences as a learning signal.

\subsection{Amplification of Motivic Recurrence}
\label{sec:wce_results}

\paragraph{Memory-specific and smoothed weighting}
Context-WCE raises Long from 1.28\% to 1.34\% and Return from 0.89\% to 1.18\%, neither significantly (Table~\ref{tab:wce_results}). Dense LSD ($\lambda=0.75$) improves Return to 1.48\%, relative to CE ($p=0.048$) and its shuffled control ($p=0.012$), but the Long improvement is not significant after Holm correction. Dense weighting also alters other properties: with $\lambda=0.5$, note density drops from 7.80 to 5.10 notes/s and validation NLL increases.

Smoothed LSD gives substantially better mean recurrence (Figure~\ref{fig:recurrence_amplification}(a)). With $K=1024$, Long reaches 2.17\% and Return 1.62\% (both $p=0.001$ after correction versus CE). With $K=512$, Long and Return reach 2.57\% and 2.12\%: approximately 2.0- and 2.4-fold the CE baseline, or paired gains of 1.29 and 1.22 percentage points (both corrected $p<0.001$). Any Long rises from 21.1\% to 33.7\%, and both recurrence gains occur across all three training seeds. Static remains close to CE, while validation NLL changes from 1.4758 to 1.4816. The 512- and 1024-event configurations do not differ significantly in Long or Return, so we do not establish a uniquely optimal window.

\paragraph{Importance of weight assignment}
Shuffling eliminates the improvements with either smoothing window (Figure~\ref{fig:recurrence_amplification}(b)). The shuffled 512-event model has Long 1.18\% and Return 0.79\%, not significantly different from CE. Correct assignment improves these scores over its shuffled control by 1.39 and 1.33 percentage points, respectively (both corrected $p<0.001$). Notably, nearly identical validation NLL (1.4816 versus 1.4814) accompanies markedly different Return (2.12\% versus 0.79\%; Figure~\ref{fig:recurrence_amplification}(c)). The association with specific prediction events, rather than simply non-uniform weighting, is thus important for amplifying recurrence.

\paragraph{Robustness to evaluation span}
The gains persist when evaluation spans are matched (Table~\ref{tab:matched_span_results}): the 512-event model exceeds both CE and the shuffled control in Long under matched duration and note count (corrected $p\leq0.001$). Durational and note-density differences are therefore insufficient to explain the improvement. Nevertheless, real continuations exhibit substantially more recurrence: the final model's 2.57\% Long is approximately 16\% of the corresponding real-continuation rate (16.2\%).

\begin{table}[t]
\centering
\caption{Recurrence (\%) of smoothed LSD (512) under matched spans, mean $\pm$ SD across nine seed combinations within the same pool. Own-span results appear in Table~\ref{tab:wce_results}.}
\label{tab:matched_span_results}
\small
\setlength{\tabcolsep}{2pt}
\begin{tabular}{@{}lcccc@{}}
\toprule
& \multicolumn{2}{c}{Duration} & \multicolumn{2}{c}{Note count} \\
\cmidrule(lr){2-3}\cmidrule(lr){4-5}
Objective & Long & Return & Long & Return \\
\midrule
CE & $1.47\pm0.62$ & $1.04\pm0.58$ & $1.32\pm0.61$ & $0.92\pm0.51$ \\
LSD & $\mathbf{2.70}\pm1.33$ & $\mathbf{2.20}\pm1.01$ & $\mathbf{2.61}\pm1.07$ & $\mathbf{2.16}\pm0.80$ \\
Shuffled & $1.33\pm0.75$ & $0.89\pm0.56$ & $1.21\pm0.63$ & $0.81\pm0.48$ \\
\bottomrule
\end{tabular}
\end{table}

\section{Discussion}
\label{sec:discussion}

\paragraph{Memory and emergence}
The emergence of motivic recurrence without predefined motive labels suggests that elementary event prediction contains learning signals associated with higher-level relationships. Availability of historical information, however, is not equivalent to effective utilization. The hybrid results and interventions suggest that recurrent context and direct access through attention play complementary roles. The weaker effect of retaining only 1,024 recurrent events at initiation, compared with the noticeable reduction at continuation, suggests that direct retrieval of distant material and the maintenance of its immediate sequential context need not place the same demands on memory. The two memory pathways interact within the hybrid architecture, so this functional distinction should not be interpreted as a complete separation of stored musical information. Such specialization nevertheless occurs without explicitly assigning musical functions to individual layers. Learned hierarchy is not necessary for recurrence in the experiments, but differences in the hierarchical models' predictive performance and optimization preclude a conclusion against hierarchical compression in general.

\paragraph{Predictive accuracy and emergent capabilities}
Nearly equal aggregate NLL can coexist with markedly different musical recurrence because a single loss combines signals from dependencies operating at different temporal scales. Locally predictable events may dominate this measure, obscuring information about distant relationships; accurate teacher-forced prediction also does not guarantee long-horizon behavior during free generation. A small change in aggregate predictive error can therefore accompany a much larger change in a relatively infrequent behavioral capability. Thus, the difficulty of acquiring higher-level capabilities may lie not only in the predictive task but also in how its learning signals are distributed. The result is evidence against relying on average NLL alone to characterize structural generation, rather than evidence that NLL is an unsuitable training objective.

\paragraph{Self-supervised amplification}
The shuffled controls support the hypothesis that the predictive contribution of distant memory can identify events worthy of additional training emphasis. Temporal aggregation in performance time further provides a way to emphasize related events without explicit phrase or beat labels. Because the predictive differences are computed with and without a particular memory resource, the learning signal reflects the contribution of that resource rather than a score for a predetermined musical pattern. The model remains trained on the same elementary prediction targets, rather than being told which creative outcomes are desirable. This is particularly relevant to creative domains with many valid outcomes and difficult-to-construct evaluative supervision: the learning signal may emphasize events that matter to prediction without imposing an externally defined notion of a correct creative continuation. Whether similar self-derived signals can amplify higher-level capabilities in other domains remains an open question.

\subsection{Limitations and Future Work}

Motivic recurrence is only one component of musical organization. SSRR does not establish thematic development, harmonic progression, novelty, or aesthetic quality, and the gap to human reference recurrence remains substantial. The models have approximately 28M parameters and are trained on expressive piano performances; broader repertoires, larger models, and independent evaluation are needed to assess generalizability. Memory interventions on a single checkpoint provide mechanistic evidence for that model, not a universal division of labor across seeds and architectures. Finally, manually designed memory restrictions, temporal aggregation, and threshold calibration are inductive and hyperparameter choices, even though weights are derived from predictions rather than explicit musical labels. Future work should investigate adaptive signal redistribution and compute-matched comparisons, since weighted training adds forward computation.

\section{Conclusion}
\label{sec:conclusion}

We investigated the emergence and amplification of motivic recurrence through self-supervised next-token prediction on full-length expressive performances. Recurrent--attention hybrids facilitate recurrence, and memory interventions suggest complementary contributions to retrieving and continuing musical material. Redistributing prediction-derived learning signals within the original prediction task approximately doubles long-range recurrence and increases motivic return by a factor of 2.4. Shuffling the weights removes these gains despite nearly identical validation NLL.

Beyond music generation, these findings provide evidence that higher-level capabilities need not be explicitly specified as learning targets to emerge and be amplified. Their acquisition depends not only on what a model predicts, but also on how it organizes memory and distributes learning signals across prediction events. This suggests a promising direction for self-supervised learning in creative domains where desirable outcomes cannot be reliably specified in advance: rather than explicitly supervising higher-level capabilities, we may foster their emergence by improving how models learn from observable data alone.

\renewcommand{\bibfont}{\small}

\bibliographystyle{elsarticle-num-names}
\bibliography{ref}

@inproceedings{huang2019music,
  author    = {Huang, Cheng-Zhi Anna and Vaswani, Ashish and Uszkoreit, Jakob and Shazeer, Noam and Simon, Ian and Hawthorne, Curtis and Dai, Andrew M. and Hoffman, Matthew D. and Dinculescu, Monica and Eck, Douglas},
  title     = {{Music Transformer}: Generating Music with Long-Term Structure},
  booktitle = {International Conference on Learning Representations},
  year      = {2019},
  url       = {https://openreview.net/forum?id=rJe4ShAcF7}
}

@inproceedings{yu2022museformer,
  author    = {Yu, Botao and Lu, Peiling and Wang, Rui and Hu, Wei and Tan, Xu and Ye, Wei and Zhang, Shikun and Qin, Tao and Liu, Tie-Yan},
  title     = {{Museformer}: Transformer with Fine- and Coarse-Grained Attention for Music Generation},
  booktitle = {Advances in Neural Information Processing Systems},
  volume    = {35},
  pages     = {1376--1388},
  year      = {2022},
  doi       = {10.52202/068431-0101},
  url       = {https://proceedings.neurips.cc/paper_files/paper/2022/hash/092c2d45005ea2db40fc24c470663416-Abstract-Conference.html}
}

@article{shih2023theme,
  author  = {Shih, Yi-Jen and Wu, Shih-Lun and Zalkow, Frank and M{\"u}ller, Meinard and Yang, Yi-Hsuan},
  title   = {{Theme Transformer}: Symbolic Music Generation With Theme-Conditioned Transformer},
  journal = {IEEE Transactions on Multimedia},
  volume  = {25},
  pages   = {3495--3508},
  year    = {2023},
  doi     = {10.1109/TMM.2022.3161851}
}

@article{oore2020feeling,
  author  = {Oore, Sageev and Simon, Ian and Dieleman, Sander and Eck, Douglas and Simonyan, Karen},
  title   = {This Time with Feeling: Learning Expressive Musical Performance},
  journal = {Neural Computing and Applications},
  volume  = {32},
  pages   = {955--967},
  year    = {2020},
  doi     = {10.1007/s00521-018-3758-9}
}

@inproceedings{bradshaw2025aria,
  author    = {Bradshaw, Louis and Colton, Simon},
  title     = {{Aria-MIDI}: A Dataset of Piano {MIDI} Files for Symbolic Music Modeling},
  booktitle = {International Conference on Learning Representations},
  year      = {2025},
  url       = {https://proceedings.iclr.cc/paper_files/paper/2025/hash/f7f5f501282771c96bb3fedcc96bedfe-Abstract-Conference.html}
}

@inproceedings{vaswani2017attention,
  author    = {Vaswani, Ashish and Shazeer, Noam and Parmar, Niki and Uszkoreit, Jakob and Jones, Llion and Gomez, Aidan N. and Kaiser, {\L}ukasz and Polosukhin, Illia},
  title     = {Attention Is All You Need},
  booktitle = {Advances in Neural Information Processing Systems},
  volume    = {30},
  pages     = {5998--6008},
  publisher = {Curran Associates, Inc.},
  year      = {2017},
  url       = {https://proceedings.neurips.cc/paper/2017/hash/3f5ee243547dee91fbd053c1c4a845aa-Abstract.html}
}

@inproceedings{dao2024transformers,
  author    = {Dao, Tri and Gu, Albert},
  title     = {Transformers Are {SSMs}: Generalized Models and Efficient Algorithms Through Structured State Space Duality},
  booktitle = {Proceedings of the 41st International Conference on Machine Learning},
  series    = {Proceedings of Machine Learning Research},
  volume    = {235},
  pages     = {10041--10071},
  publisher = {PMLR},
  year      = {2024},
  url       = {https://proceedings.mlr.press/v235/dao24a.html}
}

@inproceedings{pagnoni2025byte,
  author    = {Pagnoni, Artidoro and Pasunuru, Ramakanth and Rodriguez, Pedro and Nguyen, John and Muller, Benjamin and Li, Margaret and Zhou, Chunting and Yu, Lili and Weston, Jason E. and Zettlemoyer, Luke and Ghosh, Gargi and Lewis, Mike and Holtzman, Ari and Iyer, Srini},
  title     = {{Byte Latent Transformer}: Patches Scale Better Than Tokens},
  booktitle = {Proceedings of the 63rd Annual Meeting of the Association for Computational Linguistics (Volume 1: Long Papers)},
  pages     = {9238--9258},
  publisher = {Association for Computational Linguistics},
  year      = {2025},
  doi       = {10.18653/v1/2025.acl-long.453},
  url       = {https://aclanthology.org/2025.acl-long.453/}
}

@inproceedings{hwang2026dynamic,
  author    = {Hwang, Sukjun and Wang, Brandon and Gu, Albert},
  title     = {Dynamic Chunking for End-to-End Hierarchical Sequence Modeling},
  booktitle = {International Conference on Learning Representations},
  year      = {2026},
  url       = {https://proceedings.iclr.cc/paper_files/paper/2026/hash/f1aa53cac69ef6980ca4a911ffcf278b-Abstract-Conference.html}
}

@inproceedings{fang2025perplexity,
  author    = {Fang, Lizhe and Wang, Yifei and Liu, Zhaoyang and Zhang, Chenheng and Jegelka, Stefanie and Gao, Jinyang and Ding, Bolin and Wang, Yisen},
  title     = {What Is Wrong with Perplexity for Long-Context Language Modeling?},
  booktitle = {International Conference on Learning Representations},
  year      = {2025},
  url       = {https://proceedings.iclr.cc/paper_files/paper/2025/hash/ebd6641c32ed633c2a3addc689d39896-Abstract-Conference.html}
}

@inproceedings{helm2025token,
  author    = {Helm, Falko and Daheim, Nico and Gurevych, Iryna},
  title     = {Token Weighting for Long-Range Language Modeling},
  booktitle = {Findings of the Association for Computational Linguistics: {NAACL} 2025},
  pages     = {1440--1459},
  publisher = {Association for Computational Linguistics},
  year      = {2025},
  doi       = {10.18653/v1/2025.findings-naacl.79},
  url       = {https://aclanthology.org/2025.findings-naacl.79/}
}

@misc{lee2026balancing,
  author        = {Lee, Hyunji and Singh, Joykirat and Khan, Zaid and Chen, Justin Chih-Yao and Stengel-Eskin, Elias and Sordoni, Alessandro and Cohan, Arman and Bansal, Mohit},
  title         = {Balancing Memory Pathways: Analyzing and Improving Memory Utilization in Hybrid {LMs}},
  year          = {2026},
  eprint        = {2610.06750},
  archivePrefix = {arXiv},
  primaryClass  = {cs.CL},
  note          = {arXiv preprint arXiv:2610.06750},
  url           = {https://arxiv.org/abs/2610.06750}
}

@inproceedings{dai2022missing,
  author    = {Dai, Shuqi and Yu, Huiran and Dannenberg, Roger B.},
  title     = {What Is Missing in Deep Music Generation? A Study of Repetition and Structure in Popular Music},
  booktitle = {Proceedings of the 23rd International Society for Music Information Retrieval Conference},
  pages     = {659--666},
  year      = {2022},
  url       = {https://archives.ismir.net/ismir2022/paper/000079.pdf}
}

@inproceedings{wu2023compose,
  author    = {Wu, Shih-Lun and Yang, Yi-Hsuan},
  title     = {{Compose \& Embellish}: Well-Structured Piano Performance Generation via a Two-Stage Approach},
  booktitle = {2023 IEEE International Conference on Acoustics, Speech and Signal Processing (ICASSP)},
  pages     = {1--5},
  publisher = {IEEE},
  year      = {2023},
  doi       = {10.1109/ICASSP49357.2023.10095098}
}

@inproceedings{wang2024wholesong,
  author = {Wang, Ziyu and Min, Lejun and Xia, Gus},
  title = {Whole-Song Hierarchical Generation of Symbolic Music Using Cascaded Diffusion Models},
  booktitle = {International Conference on Learning Representations},
  year = {2024},
  url = {https://proceedings.iclr.cc/paper_files/paper/2024/hash/39d239a30bb40536a5e4e78b5780ba82-Abstract-Conference.html}
}

@article{yi2025perceivers,
  author  = {Yi, Yungang and Li, Weihua and Kuo, Matthew M. Y. and Bai, Quan},
  title   = {{PerceiverS}: A Multi-Scale Perceiver With Effective Segmentation for Long-Term Expressive Symbolic Music Generation},
  journal = {IEEE Transactions on Audio, Speech and Language Processing},
  volume  = {33},
  pages   = {3975--3987},
  year    = {2025},
  doi     = {10.1109/TASLPRO.2025.3611836}
}

@inproceedings{gu2024mamba,
  author = {Gu, Albert and Dao, Tri},
  title = {Mamba: Linear-Time Sequence Modeling with Selective State Spaces},
  booktitle = {Conference on Language Modeling},
  year = {2024},
  url = {https://proceedings.colm.cc/paper_files/paper/2024/hash/12564fe3900e4e2cefb52d4b4ad40625-Abstract-Conference.html}
}

@inproceedings{arora2024zoology,
  author = {Arora, Simran and Eyuboglu, Sabri and Timalsina, Aman and Johnson, Isys and Poli, Michael and Zou, James Y. and Rudra, Atri and R{\'e}, Christopher},
  title = {Zoology: Measuring and Improving Recall in Efficient Language Models},
  booktitle = {International Conference on Learning Representations},
  year = {2024},
  url = {https://proceedings.iclr.cc/paper_files/paper/2024/hash/448fc91f669c15d10364ee01d512cc10-Abstract-Conference.html}
}

@inproceedings{ren2025samba,
  author = {Ren, Liliang and Liu, Yang and Lu, Yadong and Shen, Yelong and Liang, Chen and Chen, Weizhu},
  title = {Samba: Simple Hybrid State Space Models for Efficient Unlimited Context Language Modeling},
  booktitle = {International Conference on Learning Representations},
  year = {2025},
  url = {https://proceedings.iclr.cc/paper_files/paper/2025/hash/84a7fc24ed52e8eff514c33e8ac76ea3-Abstract-Conference.html}
}

@misc{xu2026efficient,
  author = {Xu, Jinhan and Tang, Xing and Yang, Houpeng and Zhang, Haoran and Yuan, Shenghua and Chen, Jiatao and Xi, Tianming and Wang, Jing and Yu, Jiaojiao and Xiang, Guangli},
  title = {Efficient Long-Sequence Diffusion Modeling for Symbolic Music Generation},
  year = {2026},
  note = {arXiv preprint arXiv:2603.00576},
  url = {https://arxiv.org/abs/2603.00576}
}

@inproceedings{sun2021long,
  author = {Sun, Simeng and Krishna, Kalpesh and Mattarella-Micke, Andrew and Iyyer, Mohit},
  title = {Do Long-Range Language Models Actually Use Long-Range Context?},
  booktitle = {Proceedings of the 2021 Conference on Empirical Methods in Natural Language Processing},
  pages = {807--822},
  year = {2021},
  doi = {10.18653/v1/2021.emnlp-main.62}
}

@inproceedings{brown2020language,
  author    = {Brown, Tom B. and Mann, Benjamin and Ryder, Nick and Subbiah, Melanie and Kaplan, Jared and Dhariwal, Prafulla and Neelakantan, Arvind and Shyam, Pranav and Sastry, Girish and Askell, Amanda and Agarwal, Sandhini and Herbert-Voss, Ariel and Krueger, Gretchen and Henighan, Tom and Child, Rewon and Ramesh, Aditya and Ziegler, Daniel M. and Wu, Jeffrey and Winter, Clemens and Hesse, Christopher and Chen, Mark and Sigler, Eric and Litwin, Mateusz and Gray, Scott and Chess, Benjamin and Clark, Jack and Berner, Christopher and McCandlish, Sam and Radford, Alec and Sutskever, Ilya and Amodei, Dario},
  title     = {Language Models Are Few-Shot Learners},
  booktitle = {Advances in Neural Information Processing Systems},
  volume    = {33},
  pages     = {1877--1901},
  publisher = {Curran Associates, Inc.},
  year      = {2020},
  url       = {https://proceedings.neurips.cc/paper/2020/hash/1457c0d6bfcb4967418bfb8ac142f64a-Abstract.html}
}

@inproceedings{ouyang2022training,
  author    = {Ouyang, Long and Wu, Jeffrey and Jiang, Xu and Almeida, Diogo and Wainwright, Carroll L. and Mishkin, Pamela and Zhang, Chong and Agarwal, Sandhini and Slama, Katarina and Ray, Alex and Schulman, John and Hilton, Jacob and Kelton, Fraser and Miller, Luke and Simens, Maddie and Askell, Amanda and Welinder, Peter and Christiano, Paul F. and Leike, Jan and Lowe, Ryan},
  title     = {Training Language Models to Follow Instructions with Human Feedback},
  booktitle = {Advances in Neural Information Processing Systems},
  volume    = {35},
  pages     = {27730--27744},
  doi       = {10.52202/068431-2011},
  year      = {2022},
  url       = {https://proceedings.neurips.cc/paper/2022/hash/b1efde53be364a73914f58805a001731-Abstract-Conference.html}
}

\end{document}